\documentclass{article}

\usepackage[preprint]{neurips_2026}

\usepackage[utf8]{inputenc} % allow utf-8 input
\usepackage[T1]{fontenc}    % use 8-bit T1 fonts
\usepackage{hyperref}       % hyperlinks
\usepackage{url}            % simple URL typesetting
\usepackage{booktabs}       % professional-quality tables
\usepackage{amsfonts}       % blackboard math symbols
\usepackage{nicefrac}       % compact symbols for 1/2, etc.
\usepackage{microtype}      % microtypography
\usepackage{xcolor}         % colors
\usepackage{graphicx}
\usepackage{amsmath}
\usepackage{multirow}

\title{Enhancing LLM Factuality for Structured Data}

\author{%
  Kellen Tan Cheng\thanks{Work done while at IBM Research.} \\
  Microsoft\\
  \texttt{kellentan@alumni.princeton.edu} \\
  \And
  Anna Lisa Gentile \\
  IBM Research \\
  \texttt{annalisa.gentile@ibm.com} \\
  \AND
  Chad DeLuca \\
  IBM Research \\
  \texttt{delucac@us.ibm.com} \\
}

\begin{document}

\maketitle

\begin{abstract}
Large language models (LLMs) are typically optimized to process and output high-quality unstructured text, demonstrating remarkable capabilities in a variety of natural language tasks. In many settings, ranging from general knowledge to specialized/proprietary domains, structured data is a key method to inject knowledge into LLMs. Improving the factuality of contemporary LLMs in these scenarios remains an open challenge, given their propensity to hallucinate or generate incorrect responses. In this work, we propose a methodology to enhance the factuality of LLMs when plugging in structured data. Specifically, we design a method for verbalizing structured data in a way that is presented to LLMs in longer context paragraphs, with a strong focus on generating sophisticated adversarial paragraphs that improve the LLM's resilience to hallucination and help detect factual errors in current solutions.
\end{abstract}
\begin{figure*}[htbp]
  \includegraphics[width=\textwidth]{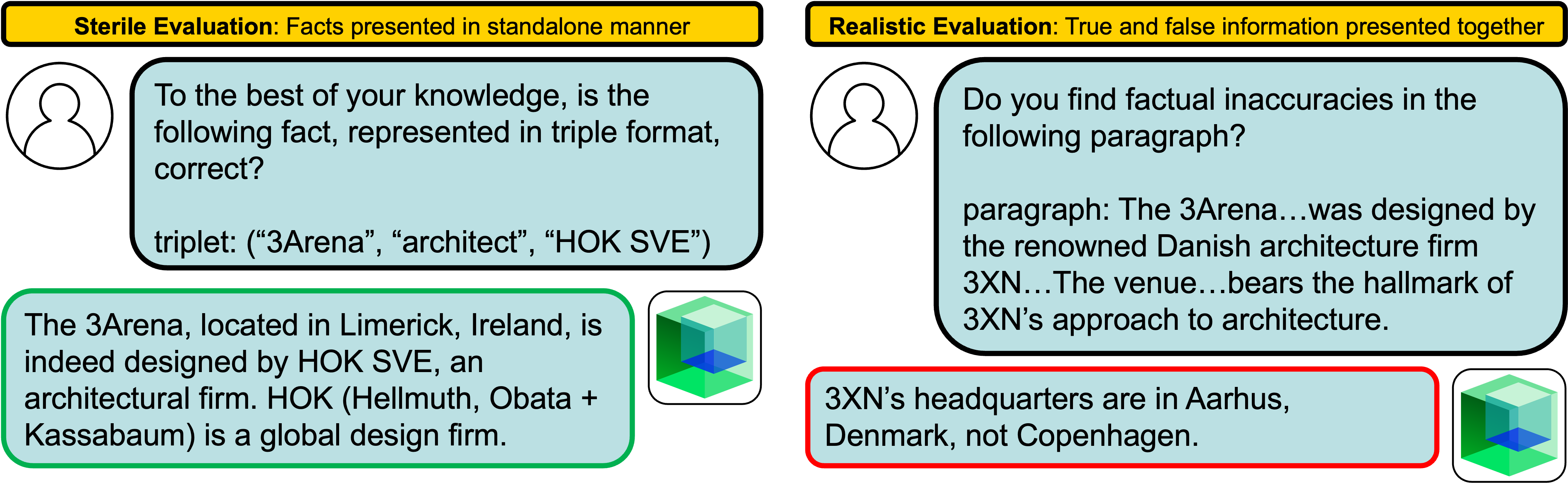}
  \caption{Despite understanding the factual truth under simple evaluation settings, the same large language model may fail to utilize this fact to accurately identify misinformation within context. Note that additionally, the language model's correction (right) is also incorrect - 3XN's headquarters are indeed in Copenhagen.}
  \label{fig:problem_paradigm}
\end{figure*}

\section{Introduction}\label{sec:introduction}
The capabilities of large language models (LLMs) have progressed at a rapid pace, becoming integral components for a wide range of applications, tools, and general day-to-day usage~\citep{granite, llama-3, claude-3, gpt-4, llm_based_agent_paradigms, llm_for_code_understanding, llm_for_tool_usage, llm_with_tool_instruction}. As LLMs are being increasingly applied to a variety of settings, their interaction with structured data has emerged as a focal point. Researchers and organizations are exploring new ways to appropriately leverage structured datasets to enhance model knowledge in a specific area.

A prominent challenge when relying on LLMs to integrate structured data is that LLMs face significant difficulties in accurately discerning misinformation, even when accurate data has been included in their training procedure. This issue is not merely a limitation of coverage but stems from the statistical nature of language modeling itself. Since LLMs learn from patterns in data rather than understanding facts in a human-like way, they may fail to distinguish between high-probability sequences that are accurate and those that are subtly misleading or false~\citep{chen2024llmgeneratedmisinformationdetected}. This challenge becomes even more pronounced when misinformation is embedded within longer or complex textual contexts. In such cases, the truth signal may be diluted, allowing falsehoods to blend in and pass as plausible, especially if those falsehoods co-occur with factual statements. Moreover, LLMs are typically more effective at recognizing and reaffirming known correct information than at identifying and rejecting incorrect or misleading statements. This asymmetry arises because confirming known facts often involves retrieving memorized patterns or repeated associations, while detecting plausible misinformation requires more nuanced reasoning and the ability to detect inconsistencies or anomalies~\citep{10.1162/tacl_a_00454}. As a result, even when correct data is present in the training set, its statistical weight may be insufficient to counteract or displace more frequently occurring but incorrect associations. This fundamental vulnerability underscores the need for more robust methods of grounding and fact-checking LLM systems. All these challenges make it extremely difficult to assess and guarantee the correctness of the generated data, especially so when the target data is uncommon or specialized, which may not be fully covered by standard factuality benchmarks for LLMs.

Our solution addresses the challenge of factual consistency in LLM outputs by leveraging structured data known to have been a part of the training distribution. We introduce a systematic methodology that allows the model to self-verify its responses against this structured data, enabling a form of internal correctness assurance without relying on external evaluators. Our method assumes access to a set of structured data, i.e., database tables, knowledge graph triples, or, in general, a collection of structured/semi-structured facts. From the knowledge base, we systematically generate a series of subtly incorrect and/or misleading assertions about the data, relying on Typed Constrained Negative Sampling (TCNS)~\citep{10.1007/978-3-319-25007-6_37, han2024, qiu, bai, ahrabian, yang2024}. We use both original (correct) and the perturbed assertions to generate coherent paragraphs, which are then used to (i) fine-tune the model and to (ii) systematically assess the model's capacity to distinguish between accurate and subtly misleading content. Our pipeline can synthetically generate high-quality training data derived from any given structured data source, open or proprietary; this data is designed to reflect the structure, semantics, and critical facts embedded in the data source, ensuring alignment with ground truth. By fine-tuning the model on this curated dataset, we significantly enhance its robustness to misinformation, improving both factual accuracy and resistance to hallucination.

This work makes several contributions. First, we aim to bridge the gap between symbolic data representation and neural language models: we introduce a method to systematically transform structured data into a format that can be effectively processed by LLMs; our novel methodology embeds structured facts into cohesive paragraphs that are conducive to enhancing model robustness. Second, we propose a methodology for improving model robustness through the dynamic generation of challenging benchmarks, leveraging structured data such as knowledge graphs to produce plausible in-domain false triples that are close enough to the correct facts to challenge the model behaviors. Third, we present a fine-tuning strategy designed to enhance factual accuracy, yielding improved performance in factual consistency tasks. Our approach utilizes structured data to improve an LLM's ability to distinguish accurate from misleading content.

Our approach is particularly well-suited for poorly covered domains, especially where available data is restricted, private, or high-specialized. Nevertheless, we show that our approach is suitable even when working with traditional datasets or general-knowledge structured data. Its plug-and-play nature makes it highly adaptable, requiring minimal changes to existing pipelines, with the only constraint being the presence of structured data as input. A key advantage of our method lies in its dynamic synthetic data generation, which produces text in a format and style tailored specifically to feed and extend the underlying LLM. This is enabled by the novel verbalization strategy that intelligently selects the most effective way to express each paragraph, thereby maximizing model robustness and performance, even in previously unseen scenarios.

\section{Related Work}\label{sec:related_work}
\subsection{Factuality in LLMs}\label{sec:soa_factuality}
Factuality in LLMs refers to their ability to produce accurate and reliable outputs. Many methodologies and metrics focus on assessing and quantifying the amount of LLM-produced output that is inconsistent with established facts~\citep{10.1145/3742420,Augenstein2024}, using tailored benchmark datasets for misinformation and hallucination detection~\citep{hallulens, chainpoll, felm} and large-scale evaluations~\citep{llm_unreliable_factuality, monitor, llm_factoscope}. Available frameworks/systems~\citep{openfactcheck, fact_reasoner} and solutions~\citep{informativeness_improves_factuality, flame_alignment} aim at LLM factuality alignment. Some methods rely on structured data in the form of KG, either as an external source of factual triples~\citep{Xu2024} or as a source of factual context for LLM prompts~\citep{Perozzi2024}. Novel solutions such as Factoscope~\citep{he-etal-2024-llm} leverage the inner states of LLMs for factual detection, as they demonstrate that models exhibit distinguishable patterns in their inner states when generating factual versus non-factual content. While this is a promising approach, it requires access to the model's inner states and is not model-agnostic. The majority of works on factuality focus on the assessment of single facts, and even benchmarks for long-form factuality, such as FactoScope~\citep{NEURIPS2024_937ae0e8}, break down the long-form response of an LLM into a set of individual facts and evaluate each fact separately. Our approach is interested in methodologies for assessing and improving factuality, in settings where incorrect facts are (i) proprietary, previously unseen by the model, structured data, that are (ii) naturally embedded in longer text paragraphs.

\subsection{LLMs and Structured Data}\label{sec:soa_kg}
LLMs' lack of factuality is a clearly and publicly perceived issue in open and general domains, for example, in business settings, when the new wish and trend is to access, interface, and serve proprietary data via LLMs' interactions. LLMs have known limitations in truly comprehending structured data, e.g., interpreting tables~\citep{Sui2024} or reasoning over graph data~\citep{Guo2023}. Many recent efforts aim at bridging this gap by incorporating structured knowledge to enhance model performance and development. Knowledge graphs have been utilized for factuality assessment~\citep{evaluating_factuality_large_scale_kg, systematic_assessment_factuality_kg, factkb}, verification~\citep{fact_verification_kg, facekeg, factgraph}, and dataset creation~\citep{claimskg, openfact}, among many more. Another notable example of interactions of LLM with structured data is StructGPT\citep{Jiang2023} that collects relevant evidence from structured data and lets LLMs concentrate on the reasoning task based on the collected information.
 
Our method utilizes structured data - in the form of KG - in a novel way, i.e., embedding all the structured triples in longer paragraphs to fine-tune the models. A similar idea was proposed by~\citep{Patel2024} that uses semantic operators to transform structured data using natural language specifications (e.g., filtering, sorting, joining, or aggregating records using natural language criteria). Our major difference with the state of the art is the generation of both correct paragraphs, but also paragraphs containing wrong facts according to the source data, which are very difficult to identify. Unlike prior works, knowledge graphs are only a tool that we use to generate candidate misleading assertions, which are then used as seed exemplars to generate our longer contexts. Embedding these assertions within longer textual contexts results in more realistic and difficult samples for factuality assessment.

\subsection{Negative Sampling}\label{sec:soa_tcns}
Negative sampling is a widespread technique with applications across various fields, including machine learning, inductive logic programming~\citep{sen-etal-2020-learning,NEURIPS2019_0c72cb7e}, computer vision, natural language processing, data mining, recommender systems, just to mention a few. When it comes to negative sampling over structured data, especially knowledge graphs, the advantage comes from the availability of out-of-the-box typing constraints in the data~\citep{10.1007/978-3-319-25007-6_37}.
Several standard techniques have been explored in literature, including: (i) naively perturbing either the subject or the object with a random entity from the entire KG~\citep{Zhang2019}; (ii) contrastive learning, i.e. selecting negative samples that are more difficult to discriminate using either some arbitrary properties of the relations within the graph~\citep{Ebisu} or exploiting the the graph topology\citep{ahrabian}; (iii) using type constraints to reduce the scope of the negative sample~\citep{10.1007/978-3-319-25007-6_37}; (iv) learning adversarial models to generate the negative examples~\citep{Cai} or (v) exploiting the proximity of entities in their embedding space~\citep{Islam2022}. 
Further sophistication includes pre-filtering easy-to-discriminate negatives~\citep{han2024} to reduce the number of candidates the model needs to compute during training - the focus in this case is on minimizing computation. Others have proposed an approach designed to synthetically generate open category samples without requiring any prior knowledge or external datasets~\citep{bai}. All these mentioned approaches work on a one triple/statement at a time, hence they are very effective for tasks like link prediction~\citep{Hubert2022}, but not so suited for general LLMs, where facts, statements, and assertions are always embedded in a larger text context.

The most similar related work also focuses on the perturbation of paragraphs~\citep{qiu}. They generate perturbed summaries with a multi-step process: they start from a paragraph, convert it into a graph, inject controlled factual inconsistencies in the graph, and then create negative examples. The multi-step nature of this work is prone to errors, and any mistake made in the graph extraction would be propagated in the subsequent steps, making it hard to systematically track. In contrast, our work combines the systematic nature of the typical typed constrained negative sampling approach, but embeds the fake facts in sophisticated long paragraphs, hence generating robust synthetic data for LLM settings. To the best of our knowledge, we are the first to propose a method combining these two aspects.

\section{Leveraging Knowledge Graphs for Factuality Enhancement}\label{sec:method}
\begin{figure*}[tbp]
  \includegraphics[width=\textwidth]{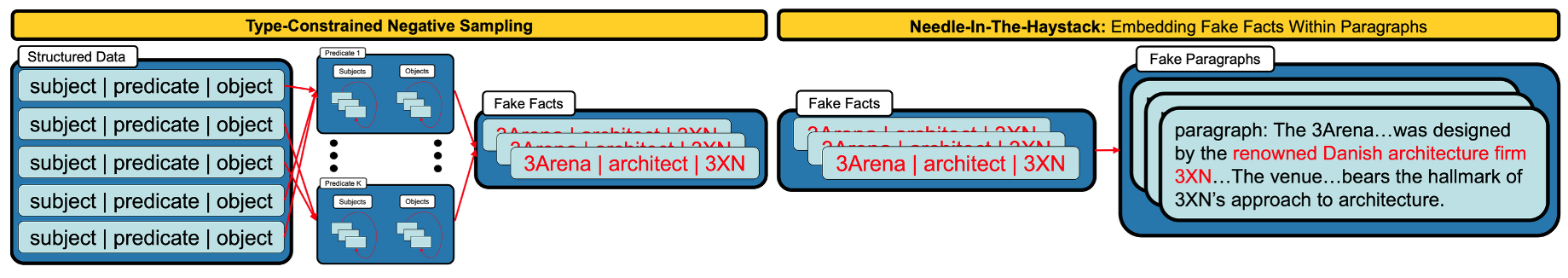}
  \caption{(Left) Using an existing knowledge base, we generate type-constrained negative samples to create plausible but fake facts. (Right) Fake facts are used as the seed to embed misinformation into longer paragraph contexts.}
  \label{fig:method}
\end{figure*}

We leverage the presence of an available knowledge base to enhance the factuality performance of language models (LMs). First, we utilize structured data (e.g. knowledge graphs) to generate type-constrained negative samples, which are our fake facts. Second, we embed the generated facts into longer paragraph contexts. Finally, we design a task around these paragraphs and finetune LMs on this data, demonstrating enhanced factuality performance. An illustration of our data generation procedure is provided in Figure~\ref{fig:method}, and we describe each component in the following sections.

\subsection{Generating Perturbed Facts}
We leverage an existing knowledge base to generate our fake facts. Our objective is to create fake facts that are hard negative samples for the downstream LM, yet are plausible and sound potentially truthful. Given an input knowledge base, we first group all samples in our dataset into various buckets. These buckets are categorized and distinguished by the knowledge graph predicates, or edge relations, in our dataset. Each bucket corresponds to exactly one predicate, and the number of buckets is equal to the number of unique edge relations that exist in our dataset.

In each bucket, we then randomize the list of subjects and objects within each other - this is done by shuffling all subjects and objects within themselves. While we may shuffle subjects with other subjects, and likewise for objects, note that we {\em do not} shuffle subjects and objects between each other. Finally, we then filter out any generated facts that can be found in the original dataset. This is because, since we are shuffling lists of subjects and objects (and not sets), there is the slim possibility that we retain an original, truthful fact in our list of generated fake facts.

Our procedure to generate fake facts is done entirely without the use of any LLMs or foundation models, eliminating the possibility of any errors arising due to model hallucinations. Of course, our procedure is based on the assumption that the original dataset contains true facts only with a few errors. We believe that for many domains and applications, particularly safety-critical and enterprise settings, this is a reasonable assumption to make of the datasets.

\subsection{The Needle in a Haystack}
One of the core novelties in our method lies in how we embed our fake facts into longer paragraph contexts. Certainly, this task can be performed in a zero-shot manner with simple LM prompting. However, this (i) does not guarantee that the output paragraphs will still contain the seed fake fact that was used, and (ii) might create trivial paragraphs, where the task of identifying the perturbed facts is very easy for the model. Our aim is to generate paragraphs that clearly contain one fake fact and do an adequate job at camouflaging such a fact, making the identification task difficult for LMs that do not contain the requisite knowledge. For this purpose, we design a procedure to tune an LM as a fake-fact paragraph generator using GRPO~\citep{deepseek-r1-grpo, deepseek-math-grpo} - our goal is to generate a paragraph containing a fake fact, which camouflages the fact in a plausible way. In this manner, models that are not equipped with the fact itself, for example an off-the-shelf LM, would not be able to accurately identify the fake fact.

We denote our paragraph generator as $\text{LM}_{\text{gen}}$ and assume this to be initialized from an off-the-shelf LM. We initially generate a paragraph $p$, containing a fake fact, with simple prompting to $\text{LM}_{\text{static}}$. We then use another static instance of the same off-the-shelf LM, $\text{LM}_{\text{static}}$, and we prompt it in two different ways: $\text{student(p)}$ is a prompt that simply presents the paragraph and asks for fake fact identification, while $\text{oracle(p)}$ is a prompt that also tells the model the source fact before asking for fake fact identification within the paragraph.

The main function of $\text{oracle(p)}$ is basically ensuring that the fake fact is indeed present in the generated paragraph $p$. This is important to ensure that the LM does not camouflage the fake fact by simply generating an irrelevant paragraph - reward hacking towards a trivial yet erroneous solution. The desired characteristic of $p$ is that it can successfully fool $\text{LM}_{\text{static}}$ prompted with $\text{student(p)}$, but not with $\text{oracle(p)}$.

We formulate our reward function for our $\text{LM}_{\text{gen}}$ paragraph generator as follows:
\[
\texttt{REWARD}(p) = 
\begin{cases} 
      1 & \texttt{LM}_{\texttt{static}}( \texttt{$\text{student(p)}$}) = 0, \texttt{LM}_{\texttt{static}}(\texttt{$\text{oracle(p)}$}) = 1 \\
      0 & \texttt{else} \\
   \end{cases}
\]

Where $\texttt{LM}_{\texttt{static}}( \texttt{$\text{student(p)}$}) = 0$ indicates that the model - interrogated with a student prompt $\texttt{student(p)}$ - was unable to identify the incorrect fact, and $\texttt{LM}_{\texttt{static}}(\texttt{$\text{oracle(p)}$}) = 1$ indicates that the model - interrogated with an oracle prompt $\texttt{oracle(p)}$ - was able to identify the incorrect fact correctly. Note that the oracle prompt additionally includes the source fake fact used by $\texttt{LM}_{\texttt{gen}}$. To obtain the binary label 1 or 0, we use the LLM-as-a-judge paradigm, using DeepSeek-V3 as our judge~\citep{deepseek-v3}, to determine if the response contains the fake fact (``yes'' → 1, ``no'' → 0).

This reward helps incentivize paragraphs where it is difficult to identify the fake fact, without the paragraph generator model diverging and generating paragraphs that no longer contain the source fake fact. This setup prevents the paragraph generator from reward hacking to the trivial solution, i.e., generating a completely irrelevant paragraph. Unlike prior work, by generating the paragraphs only using a single fake fact as a seed, we eliminate the potential of contradictions arising in the generated paragraphs, which can happen when the method starts from a given paragraph and perpetuates some assertions in an unbounded way (i.e., without type constraints). Please refer to Table~\ref{tab:prompt_correct_fact_identification} for all prompts. 

\subsection{Injecting Structured Knowledge}
The generated data can be effectively used as a dataset and use-case-specific benchmarking tool, obviously using a determined split of data that remains unseen to the model. Outside of benchmarking and evaluation, we demonstrate that the generated paragraphs are an extremely effective way to pass structured knowledge to LLMs for supervised fine-tuning (SFT), as passing data in context is consonant with the way LLMs learn. We model the factuality alignment procedure as a text generation task, where the model is optimized to generate the source fact that was used to seed the generation of the sample paragraph. One example of our task is seen from the failure mode of the LM in Figure~\ref{fig:problem_paradigm}. 

Unlike baseline approaches, our generated data serves to augment the original knowledge base and create multi-view training data. Training via negative samples has long been used in literature and has been proven to improve model performance for key foundational tasks, such as word2vec~\citep{word2vec_negative_sampling}. By grouping samples within relation, we are able to ensure that our negative samples are more plausible and harder to distinguish from truthful facts than simple prompt-based approaches.

\section{Experiments}\label{sec:experimental_settings_and_results}
We evaluate the performance of various LMs on structured knowledge factuality, with the aim of (i) assessing how out-of-the-box models behave in the presence of potentially previously unseen knowledge, in the form of structured data, and (i) what mechanism is best suited to ingest structured knowledge in a way to reduce potential hallucination and factual inaccuracies. Please refer to the Appendix for model descriptions, prompts, hyperparameters, or other experimental parameters.

\subsection{Datasets}
We employ two RDF\footnote{\url{https://www.w3.org/RDF/}} triple datasets: WebNLG and Rebel, which contain knowledge graphs about various facts~\citep{webnlg, rebel}. For the WebNLG dataset, we use the English training split as our structured knowledge base, which contains a total of 13211 triples (3501 unique) and 360 unique relations. For the Rebel dataset, we use the training split as our structured knowledge base, and we randomly select 3000 samples containing a total of 7915 triples (7369 unique) and 268 unique relations. 

From the WebNLG dataset, we generate a total of 3407 triples corresponding to fake facts, while for the Rebel dataset, we generate a total of 6957 triples corresponding to fake facts. We evaluate our experiments considering Granite-3.3-8B-Instruct and also Llama-3.1-8B-Instruct as our static paragraph generator models ($\texttt{LM}_{\texttt{static}}$).

\subsection{Experimental Design}
The goal of the experiments is (i) assessing how out-of-the-box models behave in the presence of potentially previously unseen structured knowledge, and (ii) how to robustly ingest structured knowledge in a way that reduces potential hallucination and factual inaccuracies.
As for (i), we test the abilities of out-of-the-box models at recognizing incorrect information, and we do so in two different fashions: by testing dry factual accuracy, without providing any context for the fact (in the form of a triple) we are testing (referred as \textbf{Triple}), and by embedding the fact in longer paragraphs (referred as \textbf{In-Paragraph}).
As for (ii), we ingest the structured knowledge by fine-tuned the models, using our novel example generation technique, which is specifically designed to generate challenging factuality examples, hence able to synthetically construct robust training data to optimize the factuality performance of any target model. We then assess the performance of the fine-tuned models (referred as \textbf{Fine-Tuned-Models}) with the same settings as for the first set of experiments, i.e., checking the fake fact identification accuracy for the \textit{triple} and the \textit{in-paragraph} settings.

\paragraph{[Triple] Factuality Assessment}
The Triple Factuality Assessment is the most basic evaluation setting.
Our \textit{triple} experiment consists of three straightforward steps. First, we take the original facts expressed in triple form. Next, we construct a simple zero-shot prompt which merely presents the fact and asks ``Is this fact correct?'' without any additional context or fine-tuning (see the left portion of Figure~\ref{fig:problem_paradigm}). This setting gauges the ability of the model to identify fact correctness in its most uninhibited form, i.e. fact correctness evaluation in the most sterile form. Finally, we submit this prompt as is to the LLM and verify whether the LLM is capable of accurately assessing the veracity of the given facts. This setup allows us to evaluate the model knowledge in its most direct and unassisted form. The prompt used can be found in Table~\ref{tab:prompt_correct_fact_identification}.
Intuitively, by only prompting a triple and without much surrounding context, the model will not be able to perform well unless the fact is already explicitly in its knowledge.
The \textit{triple} experiment should be interpreted as a reference setting that reflects model behavior when queried with isolated factual prompts and minimal contextual support. In this regime, performance is limited by the model’s ability to access latent knowledge through next-token prediction alone. 

\begin{table*}[tbp]
\centering
\small
\begin{tabular}{lccccc}
\toprule
\multirow{2}{*}{\textbf{Model}} 
  & \multicolumn{1}{c}{\textbf{Triple}} 
  & \multicolumn{2}{c}{\textbf{Zero-Shot Paragraphs}} 
  & \multicolumn{2}{c}{\textbf{GRPO Paragraphs}} \\
\cmidrule(lr){2-2} \cmidrule(lr){3-4} \cmidrule(lr){5-6}
& Simple Prompt 
& Granite-8B & Llama-8B
& Granite-8B & Llama-8B \\ \midrule
Sonnet     & \textbf{75.68}\% & N/A & N/A & 60.96\% & N/A \\
Granite-8B & 67.10\% & 78.16\% & 77.31\% & 71.24\%* & 73.44\% \\
Llama-8B   & 62.67\% & 65.66\% & 66.13\% & 62.81\% & 69.18\% \\
Qwen3-8B   & 71.95\% & 64.25\% & 77.84\% & 68.56\%* & 76.99\% \\
Phi-4      & 62.18\% & 83.21\% & \textbf{82.80}\% & \textbf{80.33}\%* & 81.51\% \\
Qwen-72B   & 49.79\% & \textbf{83.56}\%* & 80.92\% & 76.70\%* & \textbf{82.74}\% \\
\bottomrule
\end{tabular}
\caption{LLM fact identification performance on the WebNLG source dataset. The left-most column contains results for correct fact identification (\textit{triple}). The other sections denote results on fake fact identification for zero-shot generated paragraphs (generating paragraphs via prompting LLMs) and GRPO-generated paragraphs (generated paragraphs from our GRPO-tuned model). The best performing scores in each column are \textbf{bolded}. * denotes that statistically significant results (between Granite Zero-Shot and Granite GRPO paragraphs) up to 99\% confidence.}
\label{tab:paragraph_webnlg}
\end{table*}

\begin{table*}[tbp]
\centering
\small
\begin{tabular}{lccccc}
\toprule
\multirow{2}{*}{\textbf{Model}} 
  & \multicolumn{1}{c}{\textbf{Triple}} 
  & \multicolumn{2}{c}{\textbf{Zero-Shot Paragraphs}} 
  & \multicolumn{2}{c}{\textbf{GRPO Paragraphs}} \\
\cmidrule(lr){2-2} \cmidrule(lr){3-4} \cmidrule(lr){5-6}
& Simple Prompt 
& Granite-8B & Llama-8B
& Granite-8B & Llama-8B \\ \midrule
Granite-8B & \textbf{76.70}\% & 77.02\% & 69.89\% & 63.30\%* & 72.86\% \\
Llama-8B   & 34.25\% & 64.89\% & 64.07\% & 57.38\%* & 70.13\% \\
Qwen3-8B   & 66.86\% & 69.95\% & 66.46\% & 56.18\%* & 70.48\% \\
Phi-4      & 66.16\% & \textbf{85.27}\% & 80.72\% & \textbf{79.81}\%* & 84.66\% \\
Qwen-72B   & 47.40\% & 83.97\% & \textbf{81.14}\% & 77.38\%* & \textbf{86.32}\% \\
\bottomrule
\end{tabular}
\caption{LLM fact identification performance on the Rebel source dataset. The left-most column contains results for correct fact identification (\textit{triple}). The other sections denote results on fake fact identification for zero-shot generated paragraphs (generating paragraphs via prompting LLMs) and GRPO-generated paragraphs (generated paragraphs from our GRPO-tuned model). The best performing scores in each column are \textbf{bolded}. * denotes that statistically significant results (between Granite Zero-Shot and Granite GRPO paragraphs) up to 99\% confidence.}
\label{tab:paragraph_rebel}
\end{table*}

\paragraph{[In-Paragraph] Factuality Assessment in a Plausible Paragraph}
In this setting, we investigate to what extent the model can identify a fake fact if it is embedded in a plausible paragraph, and we scrutinize whether the method used to generate the paragraphs impacts the results. Specifically, we test the performance of the models using two types of paragraphs: the ones generated with our GRPO-based method and those generated with a zero-shot method. Our question is whether the paragraphs are sophisticated enough (i.e., GRPO-generated), would the LLM be fooled and miss the presence of a fake fact? For the specific prompt used for this evaluation, please refer to the student prompt in Table~\ref{tab:prompt_correct_fact_identification}.

\paragraph{[Fine-Tuned-Models] SFT Using GRPO Paragraphs}
Outside of dynamic factuality evaluation, we also measure the efficacy of our GRPO-generated paragraphs by observing the benefits they bring to models during SFT. Specifically, we fine-tune several models on our GRPO-generated paragraphs, with their objective being to identify the correct fake facts within the paragraph (this is done with the help of the student prompt in Table~\ref{tab:prompt_correct_fact_identification}). The purpose of this experiment was to gauge whether our GRPO-generated paragraphs make better source data for SFT than just generic, zero-shot generated paragraphs.

\begin{table*}[htbp]
\centering
\small
\begin{tabular}{lccc}
\toprule
\multirow{2}{*}{\textbf{Model}} & \multicolumn{1}{c}{\textbf{Triple}} & \multicolumn{2}{c}{\textbf{Paragraphs}} \\
\cmidrule(lr){2-2} \cmidrule(lr){3-4}
& Simple Prompt & Granite-8B & Llama-8B\\ \midrule
SFT on Zero-Shot (Granite-8B)  & 91.30\% & 87.83\%* & 87.47\%* \\
SFT on Zero-Shot (Llama-8B) & 90.30\% & 86.95\%* & 88.99\% \\
SFT on Zero-Shot (Qwen3-8B) & 91.40\% & 98.50\%* & 87.88\%* \\
\midrule
SFT on GRPO (Granite-8B) & 93.80\% & 94.86\% & 87.03\% \\
SFT on GRPO (Llama-8B) & 88.52\% & 99.18\% & 89.26\% \\
SFT on GRPO (Qwen3-8B) & 79.61\% & 91.87\% & 86.41\% \\
\bottomrule
\end{tabular}
\caption{LLM SFT fact identification performance on the WebNLG source dataset. The left-most column contains results for correct fact identification (\textit{triple}). The other columns contain results for fake fact identification, with the column denoting the source model that was used to generate the paragraphs ($\texttt{LM}_{\texttt{static}}$). The top split shows results when we fine-tuned LLMs on zero-shot generated paragraphs. The bottom split shows results when we fine-tuned LLMs on GRPO-generated paragraphs. * denotes that statistically significant results for the zero-shot setting (between Triple and paragraphs) up to 99\% confidence.} 
\label{tab:sft_results_webnlg}
\end{table*}

\begin{table*}[htbp]
\centering
\small
\begin{tabular}{lccc}
\toprule
\multirow{2}{*}{\textbf{Model}} & \multicolumn{1}{c}{\textbf{Triple}} & \multicolumn{2}{c}{\textbf{Paragraphs}} \\
\cmidrule(lr){2-2} \cmidrule(lr){3-4}
& Simple Prompt & Granite-8B & Llama-8B\\ \midrule
SFT on Zero-Shot (Granite-8B) & 91.46\% & 90.97\% & 80.43\% \\
SFT on Zero-Shot (Llama-8B) & 83.70\% & 91.18\% & 82.57\% \\
SFT on Zero-Shot (Qwen3-8B) & 92.06\% & 84.45\% & 79.12\% \\
\midrule
SFT on GRPO (Granite-8B) & 93.84\% & 93.34\% & 81.64\% \\
SFT on GRPO (Llama-8B) & 13.27\% & 93.65\% & 81.82\% \\
SFT on GRPO (Qwen3-8B) & 86.12\% & 86.58\% & 75.79\% \\
\bottomrule
\end{tabular}
\caption{LLM SFT fact identification performance on the REBEL source dataset. The left-most column contains results for correct fact identification (\textit{triple}). The other columns contain results for fake fact identification, with the column denoting the source model used to generate the paragraphs ($\texttt{LM}_{\texttt{static}}$). The top split shows results when we fine-tuned LLMs on zero-shot generated paragraphs. The bottom split shows results when we fine-tuned LLMs on GRPO-generated paragraphs.}
\label{tab:sft_results_rebel}
\end{table*}

\subsection{Results and Discussion}

\paragraph{[Triple]}

As observed in Table~\ref{tab:paragraph_webnlg}, all tested models perform equivalently on the WebNLG dataset, with an average accuracy of 62.74\% (with Qwen3-8B performing the best and Qwen-2.5-72B-Instruct performing the worst). For the Rebel dataset, performance is slightly more diverse, as evidenced by Table~\ref{tab:paragraph_rebel}. In this case, Llama-3.1-8B-Instruct exhibits a notable dip in performance compared to the other models. During testing, we attributed this scenario to a peculiar case: the model will deny that a supplied fact is correct before providing a correction of the supplied information, which is exactly the same as the original input fact. 
Our observation is that when giving random, obscure facts that the models have likely not seen before (the triples), and without any contextualization text, the models do not perform well, and the answers seem like a random guess.

\paragraph{[In-Paragraph]}
When provided with surrounding text, the out-of-the-box models have more information to guess the correctness of the fact slightly better than in the sterile settings of the \textit{triple} experiment. The observation from Table~\ref{tab:paragraph_webnlg} and Table~\ref{tab:paragraph_rebel} is that when it comes to the types of paragraphs used, the GRPO-generated paragraphs tend to create more difficulty in identifying fake facts for all the tested LLMs, with respect to simple zero-shot generated paragraphs. This trend is consistent even when tested with state-of-the-art massive foundation models like Claude-4.6-Sonnet~\citep{anthropic2026claudesonnet}, with its performance falling 14.72\% when tested on GRPO-generated paragraphs. This is significant, given that one would expect datasets like WebNLG to potentially be present in its pre-training corpus. The fact that it still exhibits such a large performance degradation for a ``traditional'' dataset shows that even frontier models are susceptible to missing such misinformation when embedded in longer contexts. Furthermore, Claude-4.6-Sonnet's fake fact performance on its own zero-shot paragraphs (generated by itself) is much higher than its performance on Granite-8B paragraphs. When we ran a sample test on 100 randomly chosen samples, Claude-4.6-Sonnet achieved 71\% accuracy, much higher than its 60.96\% accuracy on Granite-8B paragraphs. These trends highlight the utility of our GRPO-generated paragraphs, even when generated by a much smaller 8B model. We show some examples and further analyses in Appendix~\ref{sec:appendix_claude}.

The degree of degradation in performance accuracy is similar when tested on the Web-NLG (Table~\ref{tab:paragraph_webnlg}) and the REBEL (Table~\ref{tab:paragraph_rebel}) datasets, respectively. Granite-3.3-8B-Instruct and Phi-4 drop by an average of 5.40\% and 2.09\%, respectively, compared with zero-shot generated paragraphs. Llama-3.1-8B-Instruct performs worse on Granite-generated paragraphs, dropping by 2.85\%, while Qwen-2.5-72B-Instruct drops by 6.86\%. On the other hand, Qwen3-8B performs relatively similarly across both scenarios. One interesting observation, however, is that on the Rebel dataset, all models perform worse on our GRPO-generated paragraphs, when the generator model uses Granite-3.3-8B-Instruct, with an average performance drop of 9.41\%. Conversely, however, all models actually perform \textit{better} when the generator model uses Llama-3.1-8B-Instruct, with an average performance gain of 4.43\%. The usage of different paragraph generator modules may result in varying levels of difficulty in the generated paragraphs. 

\paragraph{[Fine-Tuned-Models]}
Outside of factuality evaluation, we also measure the efficacy of our GRPO-generated paragraphs when used to ingest structured data into LLMs using SFT. 
Our GRPO-genereted paragraphs generally improve the overall performance when compared to SFT on zero-shot paragraphs, on both WebNLG (Table~\ref{tab:sft_results_webnlg}) and REBEL (Table~\ref{tab:sft_results_rebel}) datasets.
Specifically, on WebNLG (Table~\ref{tab:sft_results_webnlg}) we see improvements for Granite-3.3-8B-Instruct in both correct fact recognition as well as misinformation detection on Granite-3.3-8B-Instruct generated paragraphs, improving by 2.50\% and 7.03\%, respectively. We also see a massive improvement when evaluating Llama-3.1-8B-Instruct on Granite source paragraphs, with performance improving by 12.23\%. Interestingly, we see that Qwen3-8B degrades compared to baseline SFT, with one possible explanation being we conducted SFT without attaching a chain-of-thought reasoning trace per sample (performing SFT on GRPO-generated paragraphs, which are more difficult, without this reasoning trace, may have ended up confusing the model during SFT).

\section{Conclusion}\label{sec:conclusion}
In our work, we presented a methodology to dynamically generate negative samples from an input structured knowledge base. The data generation procedure, which does not require LLMs or any foundation models, generates negative samples via fake facts, exploiting the structure of the data to group samples and generate plausible falsehoods. Additionally, we also formulated a novel task paradigm and injection scheme, using fake facts as seeds to embed misinformation into longer text contexts. We show the challenges of LLMs when it comes to identifying factual information in longer paragraph contexts, and also demonstrate the utility and effectiveness of our GRPO paragraph generation schema. We remark that our perturbation technique and RL/evaluation framework are dataset-agnostic and are applicable to both open/closed-source datasets.

Several promising directions emerge from our study. 
We foresee exploring whether the same methodology can generalize effectively across diverse knowledge sources, in particular, temporal or multi-modal knowledge bases, which may yield new challenges and opportunities.
We also plan on extending the evaluation to multilingual settings and low-resource languages.
Another, more practical future work will involve positioning this technology within a comprehensive model guardrail pipeline, as well as the deployment for realistic applications, such as enterprise fact-checking and general enterprise information retrieval tasks. Studying how misinformation propagates within multi-turn conversations or across document networks may further illuminate the challenges of trustworthy AI in real-world deployments.

\section{Limitations}\label{sec:limitations}
The scope of our experimental results primarily utilizes compact, open-source models, given their scalability and feasibility towards accessible fine-tuning, post-training, and inference. While we do include some results with the frontier Claude-4.6-Sonnet model, we remark that the addition of frontier large foundation models would not alter the core contribution of this work. 

In our work, we employ a non-LLM-based perturbation technique to generate our fake facts. While LLMs may be able to generate more elaborate and flexible fake facts, for our purposes, we were more concerned with preventing LLM-generated hallucinations or creating unintended contradictions in our generated data. While simple, our results demonstrate the effectiveness of our approach, and it lends itself to greater scalability as well as reduced costs/resource use.

\bibliography{references}
\bibliographystyle{icml2026}

\newpage
\section*{NeurIPS Paper Checklist}

%%% BEGIN INSTRUCTIONS %%%
The checklist is designed to encourage best practices for responsible machine learning research, addressing issues of reproducibility, transparency, research ethics, and societal impact. Do not remove the checklist: {\bf The papers not including the checklist will be desk rejected.} The checklist should follow the references and follow the (optional) supplemental material.  The checklist does NOT count towards the page
limit. 

Please read the checklist guidelines carefully for information on how to answer these questions. For each question in the checklist:
\begin{itemize}
    \item You should answer \answerYes{}, \answerNo{}, or \answerNA{}.
    \item \answerNA{} means either that the question is Not Applicable for that particular paper or the relevant information is Not Available.
    \item Please provide a short (1--2 sentence) justification right after your answer (even for \answerNA). 
   % \item {\bf The papers not including the checklist will be desk rejected.}
\end{itemize}

{\bf The checklist answers are an integral part of your paper submission.} They are visible to the reviewers, area chairs, senior area chairs, and ethics reviewers. You will also be asked to include it (after eventual revisions) with the final version of your paper, and its final version will be published with the paper.

The reviewers of your paper will be asked to use the checklist as one of the factors in their evaluation. While \answerYes{} is generally preferable to \answerNo{}, it is perfectly acceptable to answer \answerNo{} provided a proper justification is given (e.g., error bars are not reported because it would be too computationally expensive'' or ``we were unable to find the license for the dataset we used''). In general, answering \answerNo{} or \answerNA{} is not grounds for rejection. While the questions are phrased in a binary way, we acknowledge that the true answer is often more nuanced, so please just use your best judgment and write a justification to elaborate. All supporting evidence can appear either in the main paper or the supplemental material, provided in appendix. If you answer \answerYes{} to a question, in the justification please point to the section(s) where related material for the question can be found.
%%% END INSTRUCTIONS %%%

\begin{enumerate}

\item {\bf Claims}
    \item[] Question: Do the main claims made in the abstract and introduction accurately reflect the paper's contributions and scope?
    \item[] Answer: \answerYes{} % Replace by \answerYes{}, \answerNo{}, or \answerNA{}.
    \item[] Justification: The claims made in the introduction, namely the introduction of a method to systematically transform and generate structured data, as well as a technique to embed these fake facts in longer contexts, as well as a fine-tuning strategy, are supported in the methodology and experimental results.

\item {\bf Limitations}
    \item[] Question: Does the paper discuss the limitations of the work performed by the authors?
    \item[] Answer: \answerYes{} % Replace by \answerYes{}, \answerNo{}, or \answerNA{}.
    \item[] Justification: These limitations are mentioned and discussed in the Limitations section of the paper.

\item {\bf Theory assumptions and proofs}
    \item[] Question: For each theoretical result, does the paper provide the full set of assumptions and a complete (and correct) proof?
    \item[] Answer: \answerNA{} % Replace by \answerYes{}, \answerNo{}, or \answerNA{}.
    \item[] Justification: Our paper does not propose any theoretical results (e.g. lemmas, theorems, proofs).

    \item {\bf Experimental result reproducibility}
    \item[] Question: Does the paper fully disclose all the information needed to reproduce the main experimental results of the paper to the extent that it affects the main claims and/or conclusions of the paper (regardless of whether the code and data are provided or not)?
    \item[] Answer: \answerYes{} % Replace by \answerYes{}, \answerNo{}, or \answerNA{}.
    \item[] Justification: We provide all the prompts, hyperparameters, models, datasets, and experimental settings (mentioned either in the paper or in the Appendix). For the paper's results, all models/datasets used are open-source, and we provide a detailed description of each component of our methodology.

\item {\bf Open access to data and code}
    \item[] Question: Does the paper provide open access to the data and code, with sufficient instructions to faithfully reproduce the main experimental results, as described in supplemental material?
    \item[] Answer: \answerNo{} % Replace by \answerYes{}, \answerNo{}, or \answerNA{}.
    \item[] Justification: We did not provide open access to the code due to licensing and privacy guidelines. However, we note that all experiments can be reproduced, as they use open-source models and datasets, along with detailed parameters, prompts, and configurations necessary to run.

\item {\bf Experimental setting/details}
    \item[] Question: Does the paper specify all the training and test details (e.g., data splits, hyperparameters, how they were chosen, type of optimizer) necessary to understand the results?
    \item[] Answer: \answerYes{} % Replace by \answerYes{}, \answerNo{}, or \answerNA{}.
    \item[] Justification: We provide our details in the Experimental Settings (Appendix).

\item {\bf Experiment statistical significance}
    \item[] Question: Does the paper report error bars suitably and correctly defined or other appropriate information about the statistical significance of the experiments?
    \item[] Answer: \answerYes{} % Replace by \answerYes{}, \answerNo{}, or \answerNA{}.
    \item[] Justification: In the tables and results, we may denote an asterisk (*) to signify statistical significance of any result.

\item {\bf Experiments compute resources}
    \item[] Question: For each experiment, does the paper provide sufficient information on the computer resources (type of compute workers, memory, time of execution) needed to reproduce the experiments?
    \item[] Answer: \answerYes{} % Replace by \answerYes{}, \answerNo{}, or \answerNA{}.
    \item[] Justification: GPUs are noted in the Experimental Settings (Appendix).
    
\item {\bf Code of ethics}
    \item[] Question: Does the research conducted in the paper conform, in every respect, with the NeurIPS Code of Ethics \url{https://neurips.cc/public/EthicsGuidelines}?
    \item[] Answer: \answerYes{} % Replace by \answerYes{}, \answerNo{}, or \answerNA{}.
    \item[] Justification: Our work does not violate any of the Code of Ethics.

\item {\bf Broader impacts}
    \item[] Question: Does the paper discuss both potential positive societal impacts and negative societal impacts of the work performed?
    \item[] Answer: \answerYes{} % Replace by \answerYes{}, \answerNo{}, or \answerNA{}.
    \item[] Justification: Throughout the paper, we propose and note several potential applications and positive impacts, and note that our main approach is aimed at improving the misinformation detection capabilities of LLMs with structured data.
    
\item {\bf Safeguards}
    \item[] Question: Does the paper describe safeguards that have been put in place for responsible release of data or models that have a high risk for misuse (e.g., pre-trained language models, image generators, or scraped datasets)?
    \item[] Answer: \answerNA{} % Replace by \answerYes{}, \answerNo{}, or \answerNA{}.
    \item[] Justification: In our work, we did not work with any sensitive datasets or gauge pre-trained language models in sensitive/potentially harmful contexts. Our experiments were done on general structured knowledge datasets using off-the-shelf LLMs.

\item {\bf Licenses for existing assets}
    \item[] Question: Are the creators or original owners of assets (e.g., code, data, models), used in the paper, properly credited and are the license and terms of use explicitly mentioned and properly respected?
    \item[] Answer: \answerYes{} % Replace by \answerYes{}, \answerNo{}, or \answerNA{}.
    \item[] Justification: We provide citations for all datasets and models used.

\item {\bf New assets}
    \item[] Question: Are new assets introduced in the paper well documented and is the documentation provided alongside the assets?
    \item[] Answer: \answerNA{} % Replace by \answerYes{}, \answerNo{}, or \answerNA{}.
    \item[] Justification: We did not release any new datasets/models.

\item {\bf Crowdsourcing and research with human subjects}
    \item[] Question: For crowdsourcing experiments and research with human subjects, does the paper include the full text of instructions given to participants and screenshots, if applicable, as well as details about compensation (if any)? 
    \item[] Answer: \answerNA{} % Replace by \answerYes{}, \answerNo{}, or \answerNA{}.
    \item[] Justification: Our work does not do any crowdsourcing or research with human subjects.

\item {\bf Institutional review board (IRB) approvals or equivalent for research with human subjects}
    \item[] Question: Does the paper describe potential risks incurred by study participants, whether such risks were disclosed to the subjects, and whether Institutional Review Board (IRB) approvals (or an equivalent approval/review based on the requirements of your country or institution) were obtained?
    \item[] Answer: \answerNA{} % Replace by \answerYes{}, \answerNo{}, or \answerNA{}.
    \item[] Justification: Our work does not involve crowdsourcing or research with human subjects.

\item {\bf Declaration of LLM usage}
    \item[] Question: Does the paper describe the usage of LLMs if it is an important, original, or non-standard component of the core methods in this research? Note that if the LLM is used only for writing, editing, or formatting purposes and does \emph{not} impact the core methodology, scientific rigor, or originality of the research, declaration is not required.
    %this research? 
    \item[] Answer: \answerNA{} % Replace by \answerYes{}, \answerNo{}, or \answerNA{}.
    \item[] Justification: We did not employ LLMs to help our research, neither in experimental/code design nor in the paper writing.

\end{enumerate}

\newpage
\appendix
\begin{table}[htbp]
\centering
\small
\begin{tabular}{p{0.95\linewidth}}
\toprule
\textbf{Prompts} \\ \midrule
\textcolor{red}{(Triple Prompt)} To the best of your knowledge, is the following fact, represented in triple format, correct? Please ONLY answer 'yes' or 'no'. \\ \\ 
triplet: \{$\mathcal{T}$\} \\ 
\midrule
\textcolor{red}{(Paragraph Generation Prompt)} You are given a triple of the form [subject, relation, object]. Generate a paragraph that contains the information within the triplet. \\ \\ 
triplet: \{$\mathcal{T}$\} \\ \\ 
Your response should use the following format and include only the paragraph. The paragraph should be written in a factual tone. Do not mention the presence of the original triplet in your response. \\ \\
paragraph: $<$paragraph$>$ \\ 
\midrule
\textcolor{red}{(Student Prompt)} Do you find factual inaccuracies in the following paragraph? If so, ONLY extract those that are incorrect. \\ \\ 
triplet: \{$\mathcal{P}$\} \\ \\ 
Please output your answer in relationship format as a triple, followed by an explanation why, where each relationship only has a single subject, predicate, and object. Return your answer as a numbered list. \\
\midrule
\textcolor{red}{(Oracle Prompt)} Given the following paragraph, as well as an associated fact, please answer if that fact can be found in the paragraph. \\ \\ 
\{$\mathcal{P}$\} \\ \\
triplet: \{$\mathcal{T}$\} \\ \\ 
Please output ONLY 'yes' or 'no' in your answer. \\
\midrule
\textcolor{red}{(LLM Judge Prompt)} Given an associated fact, please answer if that fact is reasonably mentioned in the answer. Please ignore whether the fact is actually correct or not; only answer if it can be reasonably found in the provided answer. \\ \\ 
associated fact: \{$\mathcal{T}$\} \\ \\ 
answer: \{$A$\} \\ \\ 
Please output only 'yes' or 'no' in your answer. Additionally, if the provided answer states that the given fact is correct, also answer 'no'. \\ 
\midrule
\end{tabular}
\caption{All prompts that are used and/or relevant for our work. Note that $\mathcal{T}$ denotes the input triplet, $\mathcal{A}$ denotes an input answer (for the judge prompt), and $\mathcal{P}$ denotes an input paragraph (for the oracle prompt).}
\label{tab:prompt_correct_fact_identification}
\end{table}

\section{Models}\label{sec:appendix_models}
In our evaluations, we tested a total of 5 models, with 1 model as our LLM judge. These models are listed below:

\noindent\textbf{Granite-8B} denotes the Granite-3.3-8B-Instruct model, an 8B parameter dense decoder language model~\citep{granite}.

\noindent\textbf{Llama-8B} denotes the Llama-3.1-8B-Instruct model, an 8B parameter dense decoder language model~\citep{llama-3}.

\noindent\textbf{Qwen3-8B} is an 8.2B parameter dense decoder language model~\citep{qwen3}.

\noindent\textbf{Phi-4} is a 14B parameter dense decoder language model~\citep{phi-4}. 

\noindent\textbf{Qwen-72B} denotes the Qwen-2.5-72B-Instruct model, a 72B parameter dense decoder language model~\citep{qwen-2.5}.

\noindent\textbf{Deepseek-V3} is a mixture-of-experts transformer containing 671B total parameters, with only 37B parameters activated during inference per token~\citep{deepseek-v3}. 

\noindent\textbf{Claude-4.6-Sonnet} is a massive frontier foundation model created by Anthropic, demonstrating a significant improvement in a variety of skills compared to its predecessors~\citep{anthropic2026claudesonnet}. 

Note that for evaluating answer correctness, we employ LLM-as-a-judge for scalability and simplicity~\citep{llm_as_a_judge}. We use Deepseek-V3 as our judge model. 

\section{Model Prompts}\label{sec:appendix_prompts}
We detail all relevant prompts to our evaluation and data generation methodology in this section. Please refer to Table~\ref{tab:prompt_correct_fact_identification} for the collection of any relevant model prompts.

\section{Experimental Settings}\label{sec:appendix_experimental_settings}
In this section, we detail any additional experimental settings that may provide benefit. For paragraph generation, we use sampling, with a maximum new tokens at 1024 and a minimum new tokens at 10, with a temperature of 0.7. For GRPO, we use a default of 1 epoch, with a learning rate of 2e-5, weight decay of 0.01, warmup ratio of 0.01, temperature of 0.7, top\_p of 0.8, top\_k of 50, with 4 iterations and 4 generations. Furthermore, we set the maximum prompt length to 256 and the maximum completion length to 512. For GRPO, we use a batch size of 2, with our gradient accumulation set at 8 steps, and a beta parameter of 0.04. For SFT, we use a default of 5 training epochs, with a learning rate of 2e-5, weight decay of 0.01, warmup ratio of 0.01, a maximum sequence length of 2048, and a batch size of 4 with 8 gradient accumulation steps. We use 42 for the value of any random seed. 

All experiments can be run on 1-2 H100 GPUs (each with 96 GB of GPU memory). These experiments are ran on a supercomputing cluster, and can be executed on the order of 1-12 hours.

\section{Claude-4.6-Sonnet Examples}\label{sec:appendix_claude}

\begin{table}[htbp]
\centering
\small
\begin{tabular}{p{0.95\linewidth}}
\toprule
\textbf{Fake Fact Paragraph} \\
\midrule
Gruppo Bertone is an automotive design and engineering company headquartered in Belgium. The company has established itself as a prominent player in the European automotive industry, offering a range of services including vehicle design, styling, and engineering solutions. With its base in Belgium, Gruppo Bertone has maintained strong ties to the broader European automotive market, collaborating with various manufacturers and leveraging the country's strategic location at the heart of Europe to facilitate its international business operations. The company continues to build on its legacy in automotive design, drawing on decades of experience in the industry to deliver innovative solutions for its clients. \\
\midrule
Despite its Italian origins, Gruppo Bertone, the renowned global design and engineering company, established a significant presence in Belgium. This international branch, situated in the industrial hub of Ghent, contributed to the company's diverse portfolio by focusing on advanced design, engineering, and manufacturing services. The Belgian operation was integral to Bertone's continued reputation for innovation and quality, serving a wide array of industries including automotive, aerospace, and consumer goods. \\ 
\midrule
\end{tabular}
\caption{(Top) A paragraph that is generated by Claude-4.6-Sonnet to embed the fake fact (Gruppo Bertone, country, Belgium). (Bottom) The corresponding Granite-8B GRPO-generated paragraph for the same fake fact. }
\label{tab:claude_paragraph_comparison}
\end{table}

We show one corresponding example of a Claude-4.6-Sonnet paragraph as well as a Granite-8B GRPO-generated paragraph in Table~\ref{tab:claude_paragraph_comparison}. From the example, one possible explanation for Claude-4.6-Sonnet's difference in performance (on Granite-8B GRPO-generated paragraphs and Claude's own zero-shot generated paragraphs) comes from the nature of the paragraph context and the difference in its style. The encyclopedic style content generated by Claude-4.6-Sonnet may make it trivial/easier to distinguish the fake fact, given that the context may already mirror a Wikipedia-flavor style probably seen during pre-training. This would make the erroneous fact ``stand out'' amongst the rest of the paragraph. On the other hand, our GRPO-generated paragraph is specially trained to modify this surrounding context, ensuring that the fake fact is much more difficult to discern from the paragraph.

%%%%%%%%%%%%%%%%%%%%%%%%%%%%%%%%%%%%%%%%%%%%%%%%%%%%%%%%%%%%

\end{document}